\documentclass[11pt]{article}
\usepackage[preprint]{acl}
\usepackage{times}
\usepackage{latexsym}
\usepackage[T1]{fontenc}
\usepackage[utf8]{inputenc}
\usepackage{microtype}
\usepackage{inconsolata}
\usepackage{amsmath}
\usepackage{booktabs}
\usepackage{tabularx}
\usepackage{graphicx}
\usepackage{amssymb}
\newcommand{\tool}{RECAST}
\title{What Models Leave Behind: Building Richer CoT Traces from Answers and Actions}
\author{
  \textbf{Qi Wang\textsuperscript{1,2}},
  \textbf{Han Zheng\textsuperscript{2}},
    \textbf{Yue Xu\textsuperscript{2}},
  \textbf{Chengcheng Wan\textsuperscript{1,3}},
  \textbf{Jiaqi Deng\textsuperscript{2,4}},
  \textbf{Jiangtao Wang\textsuperscript{1}}
\\
\\
  \textsuperscript{1}Software Engineering Institute, East China Normal University, Shanghai, China \\
  \textsuperscript{2}CertainAI Inc., San Francisco, California, USA \\
  \textsuperscript{3}Shanghai Innovation Institute, Shanghai, China \\
  \textsuperscript{4}Korea Advanced Institute of Science and Technology (KAIST), Daejeon, South Korea
\\
}

\begin{document}
\maketitle
\begin{abstract}
Frontier models are naturally suited to serve as sources of supervisory signals, but due to their closed-source nature, researchers are usually unable to effectively obtain these supervisory signals. In this work, we present \tool{}, a framework for acquiring
structured, fine-grained, and verifiable process supervision
from black-box language models through Socratic planning
elicitation and evidence-grounded execution reconstruction.
Our experiments reveal that different language models share
recurring planning activities despite substantial variation
in their individual reasoning paths, providing an empirical
foundation for a reusable elicitation framework. Building
upon this shared structure, \tool{} captures intermediate
calculations, alternative solution paths, counterexamples,
and decision rationales that are frequently omitted during
plan consolidation. Among the substantive reasoning additions
identified in our follow-up audit, 61.5\% were incompletely
represented in the final plans, while \tool{} preserved all
identified propositions. Furthermore, \tool{} achieved
98.86\% accuracy in execution-fact recovery, outperforming
direct retelling of the same executions by 19.32 percentage
points. Together, these findings demonstrate the value of
acquiring reasoning information throughout the problem-solving
process. By connecting exploratory reasoning, decision
formation, and observable execution outcomes within a unified
process representation, \tool{} provides a practical approach
to acquiring high-quality supervision beyond the information
available in conventional model outputs. We hope that
\tool{} will facilitate future research into more effective
reasoning distillation and the transfer of complex agentic
capabilities from black-box teachers to student models. \tool{} are available at \url{https://github.com/C1ove-ai/RECAST-CoT}.

\end{abstract}

\section{Introduction}

Frontier language models have demonstrated remarkable
capabilities in solving complex reasoning and agentic tasks.
Yet, as these models become increasingly capable, the
reasoning processes underlying their capabilities become
increasingly inaccessible. This growing gap between model
capability and reasoning accessibility presents a fundamental
challenge for transferring advanced reasoning capabilities
to smaller, open-source models through knowledge
distillation \citep{hsieh2023distill}.

Acquiring high-quality process supervision from frontier
models is particularly challenging. Modern proprietary
models withhold their native chains of thought (CoTs)
and increasingly restrict attempts to extract intermediate
reasoning. Meanwhile, final responses often omit the
exploration of alternative solutions, intermediate
calculations, failed attempts, and corrective decisions
that contribute to successful problem solving. These
omissions become especially consequential in agentic
tasks, where reasoning unfolds across multiple stages
of planning, execution, and environmental interaction.

Existing approaches face substantial limitations under
these restrictions. As reported by TraceWitness
\citep{wang2026tracewitness}, among the evaluated
reconstruction methods, only Global CoT and \tool{}
produced scorable reconstructions on the closed-model
Web-Bench cohort. Even Global CoT completed only 28
of 100 scheduled generations, with 67 requests filtered.
Furthermore, retrospective reconstruction remains
inherently constrained by the information available
after task completion. An alternative is to acquire
decision-relevant information throughout problem solving,
before intermediate reasoning disappears during solution
consolidation.

We introduce \textbf{\tool{}},
a scalable framework for acquiring process supervision
through structured Socratic elicitation and
evidence-grounded execution reconstruction.
To the best of our knowledge, \tool{} is the first
framework to demonstrate this combination across
GPT-6.2 Astra, GPT-6.3 Astra, Claude Opus 5.5, and
Gemini 4 Neon without requiring the disclosure of
private reasoning traces. Our collection includes
over 2,000 process supervision records from GPT-6.2
Astra alone. Experiments further show that \tool{}
preserves decision-relevant reasoning frequently omitted
from final plans and achieves 98.86\% execution-fact
recovery accuracy, outperforming direct retelling
by 19.32 percentage points.

Our contributions are threefold: 
\begin{itemize}
    \item \textbf{Shared Planning Structure.} We uncover a recurring cross-model planning structure that grounds structured elicitation while preserving model-specific exploration and decisions.
    \item \textbf{The \tool{} Framework.} We propose a scalable framework pairing Socratic planning elicitation with evidence-grounded execution reconstruction to collect detailed reasoning from frontier black-box models via public interfaces.
    \item \textbf{Systematic Evaluation.} Evaluating acquisition, preservation, and fidelity, we show that \tool{} recovers intermediate rationales omitted from consolidated outputs and preserves fine-grained execution evidence across complex engineering tasks.
\end{itemize}

\begin{figure*}[h]
    \centering
    \includegraphics[width=\linewidth]{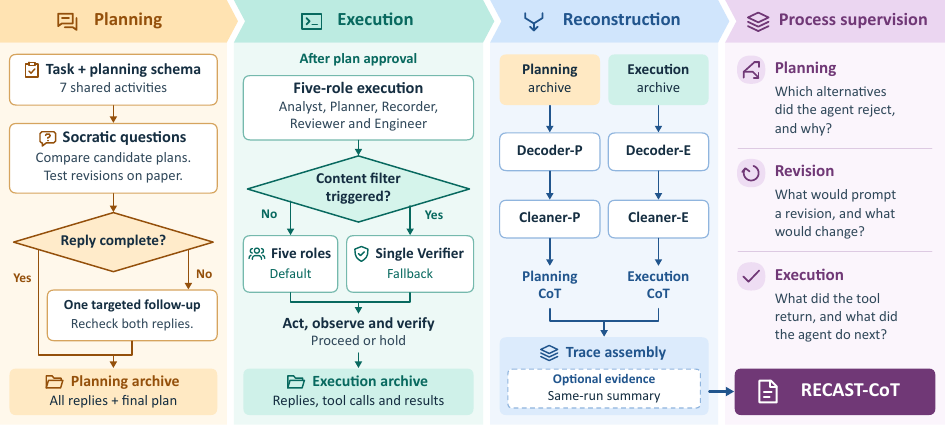}
    \caption{Overview of \tool.}
    \label{fig:overview}
\end{figure*}

\section{Related Work}

\paragraph{Rationale supervision and inversion.}
Chain-of-thought prompting elicits intermediate steps
\citep{wei2022cot}, and distillation can use teacher rationales as
auxiliary supervision \citep{hsieh2023distill}. STaR conditions a
rationale generator on the correct answer after an initial failure
\citep{zelikman2022star}. Trace Inversion generates detailed synthetic
traces using questions, answers, and optionally summaries
\citep{zhang2026inversion}. It is the closest comparison for studying
reconstruction from visible responses. The ordinary worked-solution
control in this draft isolates a prompt change within one decoder; it is
not an implementation of a trained Trace Inversion model and cannot
substitute for that comparison.

\paragraph{Access to reasoning artifacts.}
\citet{luo2026parsimonious} use a custom tool to elicit reasoning.
EchoCoT exploits replay across tool calls \citep{qu2026echocot}, and
\citet{panfilov2026traces} study replay of provider-issued reasoning
blocks. These protocols rely on different observable properties of an
interface. A failure to expose a required artifact is an observation
about the tested route. It is not a score for the quality of a candidate
rationale.

\paragraph{Faithfulness and judging.}
Plausibility and faithfulness address different questions
\citep{jacovi2020faithfulness,turpin2023language}. Here the reference,
when present, is text exposed by the API from one execution. Agreement
with that text does not establish a causal explanation of the model's
answer. We evaluate each pair in both orders because model judges can
be sensitive to response position \citep{zheng2023judging}.

\section{\tool}
\label{sec:method}

\label{sec:method}
Suppose a teacher requests a screenshot to verify a page layout, but the browser call stops before an image arrives: the request records intent, while the interruption leaves the layout unverified. \tool{} elicits decisions and predictions before implementation, then records actions and observations during execution, reconstructing a unified reasoning trace from both archives (Figure~\ref{fig:overview}).

\subsection{Planning}
\label{sec:planning}

\textbf{Empirical Motivation and Planning Schema.}
\tool{} builds on the observation that a large share of reasoning precedes implementation. In a preliminary study of $>100$ complex engineering tasks (including Web-Bench~\cite{xu2025webbench} and MiniAppBench~\cite{miniappbench2026}), over 50\% of Claude Opus 5.5's~\cite{anthropic2026opus55} reported reasoning tokens preceded its first action. Extending this analysis to DeepSeek-V4.1-Flash-1017~\cite{deepseek2026v41flash1017}, Qwen3.5-397B-A17B~\cite{qwen2026qwen35}, Qwen3.8-Max-Prime~\cite{alibaba2026qwen38prime}, GLM-5.3-Flash~\cite{zai2026glm53flash}, and Kimi-K3.1-Pro-Highspeed~\cite{moonshot2026k31pro}, we define implementation onset as the first successful workspace write (turn $\tau$) and measure planning-stage reasoning across a $T$-turn trajectory as
\begin{equation}
    \rho_{\mathrm{plan}} = \frac{\sum_{t=1}^{\tau} |r_t|}{\sum_{t=1}^{T} |r_t|},
    \label{eq:planning_ratio}
\end{equation}
where $|r_t|$ is the character count of API-visible reasoning text $r_t$ at turn $t$.
% The 50.6 percent median is verified on 16 complete
% engineering trajectories. The larger cohort requires
% separate verification before reporting its sample size.
Across our four-model MiniAppBench comparison, the median $\rho_{\mathrm{plan}}$ reaches 50.6\% over the 16 trajectories with complete API-visible reasoning records, showing that collecting only final answers and tool logs leaves substantial exploration, comparison, and decision-making unobserved. Comparing models on identical tasks further reveals seven recurring planning activities—requirement interpretation, approach comparison, architectural decomposition, interface design, algorithm specification, test design, and implementation planning—forming \tool{}'s shared schema that captures common structure while accommodating variations in order, depth, and model-specific strategy.

\textbf{Socratic Planning.}
Grounded in this schema, \tool{} decomposes planning into 17 predefined questions within a continuous dialogue to surface decisions, alternatives, and intermediate evaluations otherwise left implicit. The teacher first interprets requirements, identifies constraints, decomposes subproblems, proposes candidate approaches, checks feasibility, and eliminates unsuitable options. At node~3.6, it dry-runs remaining candidates and reports expected performance, intermediate calculations, and rejection reasons; at node~4, it audits the preferred approach for defects and overlooked boundary conditions. At nodes~6--6.7, \tool{} elicits prospective verification and revision: the teacher designs a small test, specifies what outcome would trigger reconsideration, proposes a revision, and predicts the test outcome under the revised plan—preserving decision criteria independently of subsequent execution outcomes.

\textbf{One Targeted Follow-up.}
Because teachers may omit sub-requirements (especially with multiple candidates or calculations), a turn-level completeness reviewer $\mathcal{V}$ inspects question $q_i$ and public reply $a_i$ to extract verbatim excerpts of insufficiently addressed requirements $\mathcal{M}_i$, and—if $\mathcal{M}_i \neq \varnothing$—issues one targeted follow-up to obtain supplementary reply $a_i'$ before jointly reassessing the ordered concatenation $a_i \oplus a_i'$:
\begin{align}
    \mathcal{M}_i &= \mathcal{V}(q_i, a_i), \label{eq:completeness_review} \\
    \mathcal{M}_i' &= \mathcal{V}(q_i, a_i \oplus a_i'). \label{eq:joint_review}
\end{align}
If $\mathcal{M}_i = \varnothing$, collection advances immediately; otherwise, at most one follow-up is allowed per node and any remaining omissions $\mathcal{M}_i'$ are logged before advancing. This bounded loop adapts elicitation while maintaining protocol consistency and controlling inference cost. Note that $\mathcal{V}$ checks completeness only; reasoning correctness requires separate verification.

\textbf{Planning Archive.}
At node~7, the teacher consolidates its choices into a final implementation plan $P_{\mathrm{final}}$. Because consolidation naturally drops candidate comparisons, rejected options, calculations, and revision rationales, \tool{} stores the entire dialogue alongside $P_{\mathrm{final}}$:
\begin{equation}
    \mathcal{A}_{P} = \left(\{(q_i, a_i, a_i', v_i)\}_{i=1}^{N}, P_{\mathrm{final}}\right),
    \label{eq:planning_archive}
\end{equation}
where $N$ is the number of predefined questions, $a_i'$ the optional follow-up reply, and $v_i$ the review decisions—preserving both the chosen solution and how the teacher reached it.

\subsection{Execution}
\label{sec:execution}

\textbf{Five-Role Execution (Default).}
An explicit approval (node~8) authorizes implementation. By default, a single teacher structures each public response into seven entries—with two roles repeated to link prior outcomes to next actions: (1)~\textit{Engineer} reports preceding actions and received results; (2)~\textit{Reviewer} checks results against original acceptance criteria and identifies remaining verification needs; (3)~\textit{Analyst} diagnoses the current problem and its basis; (4)~\textit{Planner} specifies the next action, intended tool call, and expected outcome; (5)~\textit{Recorder} explains considered alternatives and motivating comparisons or calculations; (6)~\textit{Reviewer} verifies action prerequisites; and (7)~\textit{Engineer} executes the tool call. This yields a continuous record of observations, decisions, actions, and verification.

\textbf{Single Verifier (Fallback).}
If a content filter blocks the five-role template, a concise \textit{Verifier} fallback states the current requirement and expected outcome, reports available evidence, issues a verdict, and decides whether to proceed or investigate further—retaining expectation–observation–action links with lower structural complexity. Because our MiniApp collection study used the Verifier directly from the first execution turn, those runs do not evaluate the fallback transition itself.

\textbf{Execution Archive.}
\tool{} records every public response alongside its ordered tool calls and arguments, binding requests to actual returns (including errors and failed operations) via unique call identifiers and preserving interrupted calls even without usable output. The archive thus captures what was attempted, what the environment returned, and what evidence informed subsequent decisions.

\subsection{Reconstruction}
\label{sec:reconstruction}

Because planning and execution involve distinct reasoning forms and evidence, \tool{} reconstructs them separately using dedicated decoders and consistency cleaners (below describes the current procedure; evaluation also includes records from earlier protocols).

\textbf{Source Archives.}
For planning, public and supplementary replies enter as individual source turns in original order with $P_{\mathrm{final}}$ appended at the end, anchoring each follow-up to when it occurred so proposal–comparison–rejection–revision progression stays intact. For execution, each turn pairs the teacher's public report with its tool calls and returns while keeping raw tool events independently available for verification, separating intended actions, attempted operations, and observed outcomes.

\textbf{Decoders (\textit{Decoder-P} and \textit{Decoder-E}).}
\textit{Decoder-P} converts the planning dialogue into a coherent first-person narrative—reframing user-directed questions, interactive phrasing, and confirmation requests into problems for the teacher to resolve while preserving logic, candidates, calculations, and rejection rationales. \textit{Decoder-E} fuses execution reports, verification entries, and tool events into a continuous first-person account connecting objective, action, observed result, and next decision; in the screenshot example, it describes the attempted browser call and interruption while leaving the layout state unresolved.

\textbf{Cleaners (\textit{Cleaner-P} and \textit{Cleaner-E}).}
\textit{Cleaner-P} audits each reconstructed planning turn against its source reply for residual conversational phrasing, confirmation requests, or semantic drift (e.g., turning a tentative proposal into a settled decision or altering a rejection rationale). \textit{Cleaner-E} verifies that relevant tool events are incorporated and the teacher's original explanation survives template removal. Both cleaners either approve a turn or return passage-level revision feedback to their decoder for up to three reconstruction–review rounds per turn.

\textbf{Trace Assembly and Optional Evidence.}
\tool{} requires per-turn cleaner approval, verifies that planning and execution archives belong to the same run in chronological order, concatenates the reconstructed planning trace, $P_{\mathrm{final}}$, and reconstructed execution trace, and cross-checks attached tool records against the raw archive to yield a unified, auditable trajectory. When an interface exposes a readable per-turn reasoning summary, decoders and cleaners may incorporate it as optional evidence alongside the public turn record (with raw tool returns remaining authoritative for observed execution outcomes); when unavailable, \tool{} reconstructs purely from public interactions and observable tool events.

\subsection{Process Supervision}
\label{sec:process-supervision}

\tool{} structures process supervision along three complementary dimensions:
\textbf{(1)~Planning} links selected approaches, considered alternatives, and motivating constraints (e.g., retaining an unusual numerical observation because no outlier threshold was specified—a rationale omitted from the final plan).
\textbf{(2)~Revision} pairs each proposed modification with its triggering condition by evaluating the same test pre- and post-revision before implementation, exposing hypothesis, failure condition, correction, and expected effect.
\textbf{(3)~Execution} connects actions and observed outcomes—including failed attempts and interrupted calls—to subsequent choices (proceed, re-verify, or revise).

\textbf{\tool{}-CoT.}
\tool{}-CoT unifies planning, revision, and execution supervision into one trajectory alongside the final deliverable and original evidence. In the screenshot example, readers recover verification intent, the attempted call, and its interruption without falsely inferring that the layout passed. Claims remain auditable against observable sources without accessing the teacher's private reasoning, providing structured process supervision for learning from black-box reasoning models.

\section{Evaluation}
\label{sec:evaluation}

\label{sec:evaluation}
We evaluate \tool{} primarily on MiniAppBench \citep{zhang2026miniapp} (with cross-model generalization on Web-Bench \citep{xu2025webbench} in Appendix~\ref{sec:webbench-paired}) through three questions: 
\begin{itemize}
    \item \textbf{RQ1 (Structure):} Do models share an underlying planning structure?
    \item \textbf{RQ2 (Elicitation):} Can \tool{} elicit and preserve reasoning lost during consolidation?
    \item \textbf{RQ3 (Fidelity):} How faithfully does \tool{} preserve observable execution decisions and facts?
\end{itemize}
% ============================================================
\subsection{Experimental Setup}
\label{sec:experimental-setup}
% ============================================================

\textbf{Baselines.}
Within-run retention baselines are \textbf{Final Answer} (terminal public response) and \textbf{Final Plan} (consolidated post-planning plan). Reconstruction baselines are \textbf{Direct Retelling} (single-pass retrospective account from task, full execution log, and final artifact), \textbf{Global CoT} (Stepwise-Querying \citep{yu2026stepwise} adaptation given task, artifact, and ordered tool calls with return statuses), and \textbf{Trace Inversion} (no-summary inversion prompt \citet{zhang2026inversion} given task and final output). \textbf{\tool{}} combines structured Socratic planning elicitation with turn-level reconstruction grounded in recorded decisions and tool observations. Input and generation differences are noted alongside results.

\textbf{Metrics.}
We evaluate planning coverage, set/sequence similarity, reasoning retention, and execution-fact recovery against visible reasoning traces, executable outputs, and archived tool observations. MiniApp record lengths use the Qwen3 tokenizer; paired comparisons weight tasks equally and report 95\% percentile CIs via 10,000 task-level paired bootstrap resamples.

% ============================================================
\subsection{RQ1. Do Different Models Exhibit Shared Planning Structures?}
\label{sec:structure}
% ============================================================

\textbf{Pre-write planning spans half of agent reasoning.}
We collect 20 planning traces across Kimi K3.1 Pro Highspeed, DeepSeek V4.1 Flash 1017, Qwen3.5 397B A17B, and GLM 5.3 Flash on five MiniAppBench tasks, defining the planning window through the first successful file write (including earlier read-only tool calls). Across the 16 runs with complete visible reasoning (four runs with later gaps are excluded only here), this window accounts for a median of \textbf{50.6\%} of all reasoning characters—showing that execution logs alone miss roughly half of an agent's reasoning.

\textbf{Seven recurring activities cover 100\% of held-out events.}
Annotating 12 discovery traces across three tasks (map annotation, format conversion, 3D escape room) with Gemini 3.1 Pro Preview yields seven recurring activities (Table~\ref{tab:planning-coverage}). Frozen before testing on two held-out tasks (scheduling, PCA visualization), this ontology covers \textbf{100.00\% (130/130)} of held-out events (vs.\ 92.89\%, 222/239, in discovery), with every activity recurring—led by algorithms (8/8), requirements and interface design (7/8 each), and testing (6/8).

\begin{table}[t]
\centering
\small
\setlength{\tabcolsep}{3pt}
\begin{tabular*}{\columnwidth}{@{\extracolsep{\fill}}lrr@{}}
\toprule
Planning activity & Discovery & Held-out \\
\midrule
Requirements and constraints & 7/12 & 7/8 \\
Approach selection & 5/12 & 4/8 \\
Architecture and modules & 10/12 & 5/8 \\
Interface and interaction & 12/12 & 7/8 \\
Algorithms and logic & 9/12 & 8/8 \\
Testing and testability & 7/12 & 6/8 \\
Implementation details & 9/12 & 5/8 \\
\midrule
Covered events & 222/239 & 130/130 \\
\textbf{Event coverage} & \textbf{92.89\%} & \textbf{100.00\%} \\
\bottomrule
\end{tabular*}
\caption{Coverage of the seven planning activities (trace counts with $\ge 1$ occurrence; bottom rows report event-level coverage).}
\label{tab:planning-coverage}
\end{table}

\begin{table}[t]
\centering
\small
\setlength{\tabcolsep}{2.5pt}
\begin{tabular*}{\columnwidth}{@{\extracolsep{\fill}}lrrrr@{}}
\toprule
Source & Full & Partial & Absent & Rate \\
\midrule
Final Answer & 0 & 3 & 10 & 0.0\% \\
Final Plan & 5 & 3 & 5 & 38.5\% \\
\textbf{\tool{} CoT} & \textbf{13} & \textbf{0} & \textbf{0} & \textbf{100.0\%} \\
\bottomrule
\end{tabular*}
\caption{Retention of the 13 substantive propositions from the follow-up audit (Rate = share fully retained).}
\label{tab:reasoning-retention}
\end{table}

\begin{figure}[t]
    \centering
    \includegraphics[width=\columnwidth]{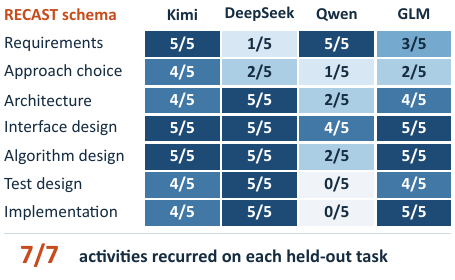}
    \caption{Planning activity distribution across four models.
    Each cell counts tasks exhibiting the corresponding activity.}
    \label{fig:planning-heatmap}
\end{figure}

\textbf{Shared activities, divergent trajectories.}
For traces $i,j$ with activity sets $A_i,A_j$ and sequences $P_i,P_j$ (retaining repeats; unique IDs for unmapped events), we measure set overlap and sequence similarity via:
\begin{align}
S_{\mathrm{set}}(i,j) &= \frac{|A_i \cap A_j|}{|A_i \cup A_j|}, \label{eq:planning-set} \\
S_{\mathrm{order}}(i,j) &= 1 - \frac{d_{\mathrm{edit}}(P_i,P_j)}{\max(|P_i|,|P_j|)}. \label{eq:planning-order}
\end{align}
Across all 190 trace pairs (Table~\ref{tab:planning-similarity}), different models on the same task (30 pairs) share substantial activity sets (\textbf{54.05\%}) but diverge sharply in sequence (\textbf{24.34\%}), whereas the same model across tasks (40 pairs) is more order-consistent (\textbf{61.99\%} set, \textbf{36.61\%} order; cross-task/cross-model: 48.62\% / 22.36\%). On scheduling, for instance, GLM plans tests before its algorithm while Kimi revisits its algorithm repeatedly before testing; only 1/8 held-out traces visits all seven activities. (Because sequence length and revisits affect $S_{\mathrm{order}}$ and pairs share 20 traces, we treat this as descriptive evidence.) This duality directly motivates \tool{}: the seven invariant activities supply reusable elicitation requirements, while Socratic dialogue preserves each teacher's unique exploration and revision path. 

As shown in Figure~\ref{fig:planning-heatmap}, despite substantial variation across models, all seven planning activities identified by \tool{} recurred on each of the two held-out tasks when pooling across models, supporting the cross-model applicability of our planning schema.

% ============================================================
\subsection{RQ2. Can \tool{} Elicit and Preserve Decision-Relevant Reasoning?}
\label{sec:elicitation}
% ============================================================

\textbf{Surgical follow-ups and 100\% retention.}
Across 100 MiniAppBench planning dialogues collected by \tool{} v0.6 (17 initial nodes/task; 1,700 responses), the completeness reviewer intervenes at only \textbf{49/1,700 nodes (2.88\%)} across 40 tasks—\textbf{36/49 (73.5\%)} targeting trial calculations and potential defects—resolving 48/49 in one follow-up (B003 remains flagged). Auditing all 49 follow-ups against full prior context (single retrospective model pass with programmatic passage checks; distinct from completeness; $\le 1$ proposition/follow-up; excluding reordering, repetition, and confirmation) identifies \textbf{13 substantive additions} (unstated calculations, counterexamples, failure conditions, alternatives, or rationales) across 13 distinct tasks—\textbf{32.5\%} of follow-up tasks (33 none; 3 ambiguous excluded).

Tracing these 13 propositions across consolidated outputs and cleaned \tool{} records (verified via contiguous whitespace-normalized matching) exposes severe consolidation loss (Table~\ref{tab:reasoning-retention}): Final Answers fully retain \textbf{0.0\%} and Final Plans retain only \textbf{38.5\%}—losing or degrading \textbf{61.5\%}—whereas \tool{} preserves \textbf{100.0\% (13/13)}.

\begin{figure}[t]
    \centering
    \includegraphics[width=\columnwidth]{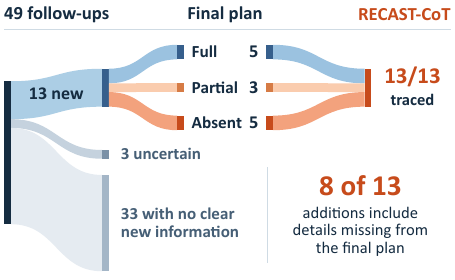}
    \caption{Coverage of follow-up information in final plans
    and reconstructed RECAST-CoT traces.}
    \label{fig:followup-sankey}
\end{figure}

\textbf{Case study: floating-point counterexample (B001).}
In image compositing (B001), the teacher initially treats exact arithmetic as an auxiliary check. Prompted by \tool{} to compare approaches and edge cases, it constructs an RGBA counterexample—bottom pixel $[1,0,0,170]$ ($\alpha_b=170/255$) and top pixel $[0,0,0,102]$ ($\alpha_t=102/255$)—where exact and binary64 red channels diverge:
\begin{align}
r_{\mathrm{exact}} &= \frac{\alpha_b(1-\alpha_t)}{\alpha_t+\alpha_b(1-\alpha_t)} = \frac{1}{2}, \label{eq:b001-exact} \\
r_{\mathrm{float}} &= 0.49999999999999994, \label{eq:b001-float}
\end{align}
flipping the rounded output from 1 to 0. The teacher then adopts exact arithmetic as its primary strategy and adds a matching self-test in delivered code. While the final plan retains only the strategy choice and expected value, \tool{} preserves the initial proposal, counterexample, and revision together.

\textbf{Verifiability and execution grounding (B052, B069).}
Recomputing all seven formalizable numerical/algorithmic subclaims yields \textbf{7/7 exact matches}. In interval scheduling (B052), the teacher proves that assigning $n$ simultaneously starting overlapping intervals requires inspecting $i-1$ tracks at step $i$, totaling
\begin{equation}
C(n) = \sum_{i=1}^{n-1} i = \frac{n(n-1)}{2},
\label{eq:b052-complexity}
\end{equation}
verified for $n=1,\ldots,64$—omitted from both final plan and answer, yet intact in \tool{}. In signal analysis (B069), a follow-up justifies retaining an unusual value ($9$) because the spec sets no outlier threshold (absent from the final plan's general pairing rules). Recomputing zero-lag Pearson $r$ from archived browser outputs yields $-0.669974$ (6 pairs) vs.\ $-0.664371$ (5 pairs), matching the browser observation ($-0.669974$; Table~\ref{tab:b069-correlation}); since the acceptance test checks only the winning lag (lag 1, where the first output observation is unused), zero-lag uniquely distinguishes the two treatments. Across the 13 propositions, B069 is the sole browser-distinguishable case, seven map to delivered code, and five concern unexecuted alternatives/earlier designs. Because B069's original rules already permitted retaining 9, observations corroborate the decision without proving follow-up causality; generalizing novelty rates or causal effects requires independent annotation and controlled trials. A supplementary mutation-testing study on 19 executable JSON tasks (Appendix~\ref{sec:executable-tests}) further shows that \tool{}'s trial-calculation and defect-checking prompts achieve 91.46\% macro-average fault detection (57/57 correct assertions) with 20.3\% fewer output tokens than generic review.

As shown in Figure~\ref{fig:followup-sankey}, RECAST-CoT preserves traceable evidence for all 13 substantive additions, including eight that were partially or entirely absent from the final plans, while retaining 10 of the corresponding follow-up replies in full.

% ============================================================
\subsection{RQ3. How Faithfully Does \tool{} Preserve the Execution Process?}
\label{sec:audit}
% ============================================================

\textbf{Near-lossless recovery of fine-grained interactions.}
From 569 accepted MiniApp records (88 task families), we exclude 23 families from an earlier browser-error analysis, pick one task per remaining family via fixed hash ordering (preferring HTML), and evaluate all 22 HTML tasks with underlying runs fixed across methods. From 74 browser calls (501 observations), we construct four binary fact queries/task (88 judgments): text entry, dropdown selection, screenshot, and interrupted call. DeepSeek V4.1 Flash 1214 generates baseline prose accounts and blindly evaluates each account at temperature zero after stripping verbatim tool returns, call IDs, and selected status fields.

\begin{table*}[t]
\centering
\small
\begin{tabular*}{0.96\textwidth}{@{\extracolsep{\fill}}lrrrrrrr@{}}
\toprule
Method & Correct & Accuracy & Tokens (Rel.) & Text entry & Dropdown & Screenshot & Interrupted \\
\midrule
Global CoT & 58/88 & 65.91\% & 3,528 (22.7\%) & 0/11 & 0/14 & 0/4 & 3/4 \\
Direct Retelling & 70/88 & 79.55\% & 1,352 (8.7\%) & 4/11 & 7/14 & 3/4 & 2/4 \\
\textbf{\tool{}} & \textbf{87/88} & \textbf{98.86\%} & \textbf{15,915 (102.4\%)} & \textbf{11/11} & \textbf{14/14} & \textbf{4/4} & \textbf{3/4} \\
\midrule
Raw Tool Logs (ref.) & 88/88 & 100.00\% & 15,536 (100.0\%) & 11/11 & 14/14 & 4/4 & 4/4 \\
\bottomrule
\end{tabular*}
\caption{Execution-fact recovery and positive browser-event breakdown on 22 HTML tasks (88 binary judgments; relative length vs.\ raw tool logs; untruncated prose; right four denominators count runs where each event occurred).}
\label{tab:readout}
\end{table*}

\begin{figure*}[t]
    \centering
    \includegraphics[width=0.95\textwidth]{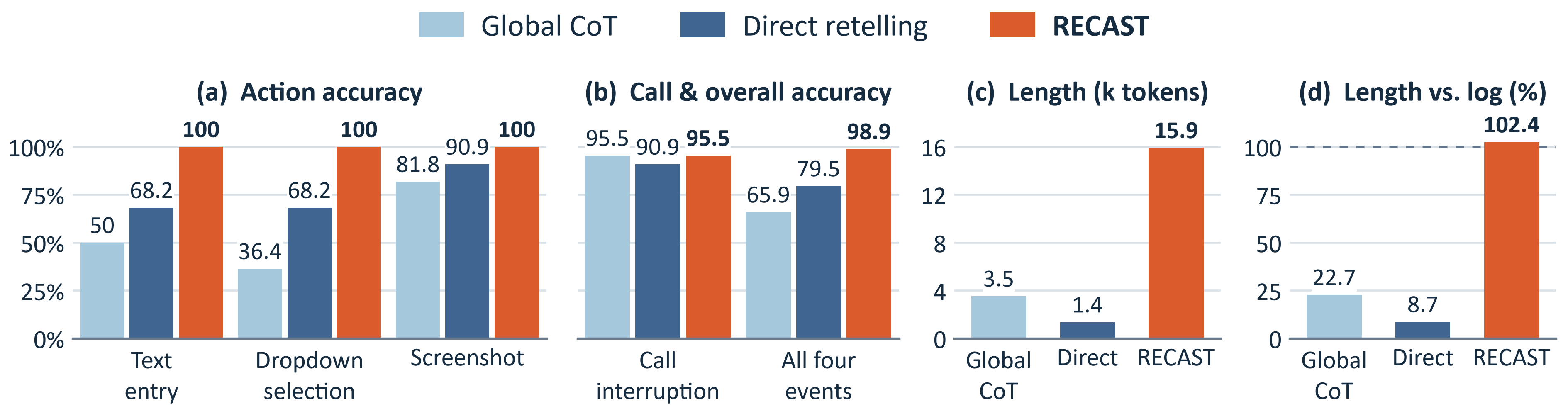}
    \caption{Execution-fact recovery and reconstructed length on MiniApp: (a) per-interaction accuracy, (b) interruption and overall accuracy, (c) mean token length (thousands), and (d) length relative to raw tool logs (dashed line: 100\%).}
    \label{fig:miniapp-comparison}
\end{figure*}

As shown in Table~\ref{tab:readout} and Figure~\ref{fig:miniapp-comparison}, \tool{} recovers \textbf{87/88 execution facts (98.86\%)}, virtually matching raw logs (88/88) while beating Direct Retelling (79.55\%, 70/88) by \textbf{+19.32 pp} (95\% CI $[11.36,28.41]$; \textbf{12 wins, 10 ties, 0 losses}) and Global CoT (65.91\%, 58/88). Crucially, \tool{} achieves \textbf{100\% accuracy across all three UI interaction categories}—recovering every text entry (11/11), dropdown selection (14/14), and screenshot (4/4), plus 3/4 interruptions—surpassing Direct Retelling and Global CoT by \textbf{31.8} and \textbf{63.6 pp} on dropdown selection. By contrast, Direct Retelling collapses concrete UI actions into broad verification summaries, missing 7/11 text entries and 7/14 dropdowns (14 of \tool{}'s 17 additional correct judgments), while Global CoT—lacking action arguments—recovers \emph{zero} positive UI actions. Full \tool{} traces average \textbf{15,915 tokens} (102.4\% of raw logs; \textbf{11.8$\times$} Direct Retelling at 8.7\% and \textbf{4.5$\times$} Global CoT at 22.7\%) because they include planning exploration alongside execution.

\textbf{High fidelity at one-third raw-log length.}
Stripping planning, code blocks, JSON, and residual fields from \tool{} yields a \textbf{4,941-token} execution-only account—\textbf{68.2\% shorter} than raw logs (15,536 tokens)—that still retains \textbf{97.73\% accuracy (86/88)} (vs.\ 96.59\%, 85/88, at 14,728 tokens when retaining planning without code/structured fields) and outperforms filtered Direct Retelling (81.82\%, 72/88, 1,321 tokens) by \textbf{+15.91 pp} (95\% CI $[7.95,25.00]$; Table~\ref{tab:length-analysis}). Truncating filtered \tool{} execution accounts to the final suffix matching filtered Direct Retelling removes 73.3\% of execution text and drops recovery from 86 to 74 vs.\ 72 (+2.27 pp, 95\% CI $[-5.68,10.23]$), confirming that discarded earlier passages carry 12 concrete interaction facts (a sensitivity check altering both content and length). Separately, no-summary Trace Inversion under our substitute generator (8,192-token cap) hits the limit on 21/22 tasks (3/88 counting incomplete runs as failures). We note that raw logs also allow 100\% recovery and conditions differ in generator, evidence, and length, leaving single-factor isolation to future work. Finally, a paired Web-Bench reanalysis (Appendix~\ref{sec:webbench-paired}) confirms cross-model generalization across open- and closed-reasoning models, reaching 100.0\% recovery on DeepSeek V4.1 Flash and 94.6\% decision alignment / 100.0\% tool-fact coverage on Claude Opus 5.5.

\section{Discussion}

\label{sec:future-work}

While RECAST acquires rich, structured, and verifiable process supervision from black-box models, translating these traces into student capabilities remains an open challenge. In practice, we recommend against relying solely on supervised fine-tuning (SFT), and instead advocate using SFT as a warm-up before transitioning to reinforcement learning (RL). Directly mimicking long teacher CoTs via SFT can induce CoT collapse and surface memorization due to teacher--student capacity and distribution mismatches \citep{li2025small,chu2025sft}. Notably, the heterogeneous structure of RECAST-CoT maps naturally to such post-warm-up objectives: planning records—capturing competing solution paths, comparative evaluations, and selection or rejection rationales—readily form verification-grounded preference pairs for Direct Preference Optimization (DPO) \citep{rafailov2023direct}; validated intermediate reasoning steps can train process reward models \citep{lightman2023verify}; and tool-grounded execution trajectories—including recorded failures, revisions, and corrective actions—support action-conditioned SFT warm-up, interactive policy learning, self-correction, and adaptive decision-making. Developing stage-specific training pipelines that pair brief SFT initialization with RL-based refinement is a promising direction to bridge process-supervision acquisition and effective reasoning transfer.

\section{Conclusion}
We present \tool{}, a framework for acquiring fine-grained, verifiable process supervision from black-box models via public interfaces. Pairing structured planning elicitation (grounded in shared cross-model activities) with evidence-grounded reconstruction, \tool{} retains 100\% of elicited rationales omitted or degraded in final plans and recovers 98.86\% of execution facts (97.73\% at 68.2\% shorter length than raw logs). These gains generalize across open- and closed-reasoning models while keeping claims auditable against tool observations. Future work will pair SFT warm-up with RL to exploit these traces without CoT collapse. Together, \tool{} lays a practical foundation for reasoning distillation and agentic capability transfer.

\section*{Limitations}
We derive the planning schema from a limited set of models and
engineering tasks. Its generalizability to other reasoning domains
remains to be established. Our evaluation measures the preservation
of observable evidence and cannot establish correspondence with
the teacher's internal reasoning. Differences in output length
and evidence availability also limit the isolation of individual
component contributions.

\section*{Ethical Considerations}
We treat RECAST-CoT as synthetic explanations grounded in
observable interactions. Any data release should undergo
appropriate sanitization and permission checks to protect
sensitive information. Researchers adopting \tool{} should
respect applicable model licenses, provider terms, and
content-safety policies.

% Confirm the scope in the Responsible NLP Checklist and acknowledgments.
\section*{AI Assistance Disclosure}
During manuscript revision, we used AI tools to condense
and polish author-written drafts and to check manuscript
formatting. The authors independently designed the entire
algorithm and workflow of \tool{}. Within the framework,
large language models (LLMs) serve as the Decoder and
Cleaner modules and operate alongside programmatic control
logic to facilitate Socratic questioning and targeted
follow-ups.

\bibliography{references}

\appendix
\section{Additional Evaluation Details and Results}
\label{app:evaluation}

% ============================================================
\subsection{Cross-Model Generalization on Web-Bench}
\label{sec:webbench-paired}
% ============================================================

To test applicability across model families and engineering environments, we conduct a paired reanalysis of Web-Bench \citep{xu2025webbench} records from TraceWitness v1 \citep{wang2026tracewitness}, retaining only tasks with valid evaluation results across every compared method: \textbf{45 shared DeepSeek V4.1 Flash tasks} (evaluated against accessible native reasoning references on planning recovery, execution recovery, and required tool-fact coverage) and \textbf{23 shared Claude Opus 5.5 tasks} (evaluated on observable decision alignment and required tool-fact coverage).

\begin{table*}[t]
\centering
\small
\begin{tabular*}{0.94\textwidth}{@{\extracolsep{\fill}}llrrr@{}}
\toprule
Target model & Metric & Global CoT & Trace Inversion & \textbf{\tool{}} \\
\midrule
DeepSeek V4.1 Flash & Planning recovery & 11.0 & 13.7 & \textbf{100.0} \\
 & Execution recovery & 20.7 & 25.8 & \textbf{100.0} \\
 & Tool-fact coverage & 51.1 & 62.6 & \textbf{100.0} \\
\midrule
Claude Opus 5.5 & Decision alignment & 58.7 & -- & \textbf{94.6} \\
 & Tool-fact coverage & 63.8 & -- & \textbf{100.0} \\
\bottomrule
\end{tabular*}
\caption{Paired reconstruction results (\%) on Web-Bench records from TraceWitness v1 across 45 shared DeepSeek tasks and 23 shared Claude Opus tasks (dashes denote methods outside the paired comparison).}
\label{tab:webbench-fidelity}
\end{table*}

As Table~\ref{tab:webbench-fidelity} shows, \tool{} achieves \textbf{100.0\%} across all annotated planning steps, execution steps, and required tool facts on DeepSeek V4.1 Flash, whereas Global CoT and Trace Inversion recover only 11.0\%--13.7\% of planning steps, 20.7\%--25.8\% of execution steps, and 51.1\%--62.6\% of tool facts. On Claude Opus 5.5, \tool{} reaches \textbf{94.6\%} decision alignment (\textbf{+35.9 pp} over Global CoT) and \textbf{100.0\%} required tool-fact coverage (\textbf{+36.2 pp}).

\begin{table}[t]
\centering
\small
\setlength{\tabcolsep}{3pt}
\begin{tabular*}{\columnwidth}{@{\extracolsep{\fill}}lrr@{}}
\toprule
Method & Mean CoT length & Relative length \\
\midrule
\multicolumn{3}{l}{\textit{DeepSeek V4.1 Flash (45 paired tasks)}} \\
Global CoT & 1.5k & 4.1\% \\
Trace Inversion & 4.7k & 13.0\% \\
\textbf{\tool{}} & \textbf{22.2k} & \textbf{61.9\%} \\
\midrule
\multicolumn{3}{l}{\textit{Claude Opus 5.5 (23 paired tasks)}} \\
Global CoT & 1.7k & 15.2\% \\
\textbf{\tool{}} & \textbf{28.4k} & \textbf{247.4\%} \\
\bottomrule
\end{tabular*}
\caption{Mean reconstructed reasoning length (tokens) and descriptive ratio to estimated native reasoning length on paired Web-Bench subsets.}
\label{tab:webbench-length}
\end{table}

Table~\ref{tab:webbench-length} contrasts reconstruction scale: whereas Global CoT and Trace Inversion compress trajectories into brief 1.5k--4.7k summaries (4.1\%--15.2\% of estimated native length), \tool{} produces detailed process records averaging 22.2k tokens on DeepSeek (61.9\% of the 45-task native mean) and 28.4k tokens on Claude Opus (247.4\% of the mean provider-reported reasoning usage across 16 runs with available records). Because reconstructed prose and provider-reported reasoning usage measure different quantities, relative length can exceed 100\% and serves strictly as a descriptive scale indicator. Complete step coverage refers to annotated reference items within the shared subset; DeepSeek calibration draws on readable same-run reasoning summaries; and differences in available inputs, lengths, and completion rates preclude attributing performance gains to any single component of \tool{}.

% ============================================================
\subsection{Supplementary Experiment: Executable Fault Detection}
\label{sec:executable-tests}
% ============================================================

Because trial calculations and defect checks account for 73.5\% of follow-up requests in RQ2 (Section~\ref{sec:elicitation}), we evaluate the practical utility of these two question types in an independent executable fault-detection study.

\paragraph{Experimental protocol.}
From the same filtered MiniAppBench pool used in RQ3 (569 accepted records across 88 families, excluding 23 families from an earlier browser-error analysis and selecting one task per remaining family via fixed hash ordering), all 19 of the resulting 43 JSON tasks with matching executable reference programs enter this evaluation. Using the same teacher model (\texttt{infron/a-6.3}) under an aggregate output cap of 9,216 tokens per task and without reference outputs or execution feedback, the model selects up to three single-field edits to example inputs and predicts a specified output property under three conditions: \textbf{Direct Prompting} (single-pass test generation), \textbf{Generic Review} (improving an initial draft), and \textbf{\tool{} Review} (applying the trial-calculation and defect-checking prompts from planning nodes 3.6 and 4 to the \emph{same} shared initial draft).

We generate 352 single-operator mutations of the reference programs; excluding 39 that fail to execute or serialize and 135 that match the reference across all candidate edits leaves 178 exposing mutations grouped into 120 distinguishable fault groups. A generated test detects a fault group only when its predicted output matches the reference program and differs from the mutant. We compute per-task detection rates and report the macro-average across tasks, estimating 95\% percentile CIs via 10,000 task-level paired bootstrap resamples.

\begin{table*}[t]
\centering
\small
\begin{tabular*}{0.94\textwidth}{@{\extracolsep{\fill}}lrrrrr@{}}
\toprule
Method & Correct assertions & Detected groups & Detection rate & Input tokens & Output tokens \\
\midrule
Direct Prompting & 55/57 & 100/120 & 88.79\% & 1,673 & 477 \\
Generic Review & 57/57 & 105/120 & 89.29\% & 6,097 & 1,520 \\
\textbf{\tool{} Review} & \textbf{57/57} & \textbf{105/120} & \textbf{91.46\%} & 6,999 & 1,211 \\
\bottomrule
\end{tabular*}
\caption{Executable test generation on 19 independent JSON tasks. Detection rate is the macro-average of per-task fault detection rates; token counts report mean API usage per task (both review conditions include the shared initial draft).}
\label{tab:executable-tests}
\end{table*}

\paragraph{Results and task-level variation.}
As shown in Table~\ref{tab:executable-tests}, \tool{} Review achieves the highest macro-average fault detection rate (\textbf{91.46\%} vs.\ 89.29\% for Generic Review and 88.79\% for Direct Prompting) and perfect assertion accuracy (\textbf{57/57} vs.\ 55/57 for Direct Prompting), while using \textbf{20.3\% fewer output tokens} than Generic Review (1,211 vs.\ 1,520, alongside a 14.8\% increase in input tokens; Direct Prompting uses the fewest tokens overall).

Task S045 illustrates how targeted questioning works: when choosing a missing coordinate to determine a dataset's principal axis, observing $d_x$ always resolves the axis whereas one possible value of $c_x$ leaves two axes possible. Against a faulty implementation that considers only the most favorable outcome per coordinate, Direct Prompting selects a distinguishing input but mispredicts $c_x$, and Generic Review produces three accurate predictions on non-distinguishing inputs; only \tool{} elicits both a distinguishing input and the correct prediction ($d_x$), detecting all 3/3 fault groups (vs.\ 2/3 for each baseline).

Across all 19 tasks, both review methods detect 105/120 aggregate fault groups: \tool{} Review gains one group on each of two 3-group tasks, loses one group on a 9-group task and a 7-group task, and ties on the remaining 15 tasks. The resulting paired mean differences are $+2.17$ pp over Generic Review (95\% CI $[-2.26, 7.60]$) and $+2.67$ pp over Direct Prompting (95\% CI $[-2.26, 9.19]$). While the average improvement remains statistically uncertain, these results illustrate how \tool{}'s structured prompts turn implicit defect hypotheses into explicit, externally testable predictions.

% ============================================================
\subsection{Additional Quantitative Breakdowns}
\label{app:additional-tables}
% ============================================================

Tables~\ref{tab:planning-similarity}--\ref{tab:length-analysis} provide the full supporting numerical tables summarized in Sections~\ref{sec:structure}--\ref{sec:audit}: planning activity-set and sequence similarity across the 190 trace pairs in RQ1 (Table~\ref{tab:planning-similarity}), zero-lag Pearson correlation verification for B069 in RQ2 (Table~\ref{tab:b069-correlation}), and the post hoc length and structure ablation on the 22 HTML tasks in RQ3 (Table~\ref{tab:length-analysis}).

\begin{table}[t]
\centering
\small
\setlength{\tabcolsep}{2pt}
\begin{tabular*}{\columnwidth}{@{\extracolsep{\fill}}lrrr@{}}
\toprule
Comparison & Pairs & Set & Order \\
\midrule
Same task, different models & 30 & 54.05 & 24.34 \\
Different tasks, same model & 40 & 61.99 & 36.61 \\
Different tasks and models & 120 & 48.62 & 22.36 \\
\bottomrule
\end{tabular*}
\caption{Mean planning activity-set and sequence similarity (\%) under different task and model conditions (Section~\ref{sec:structure}; 190 pairs sharing 20 traces).}
\label{tab:planning-similarity}
\end{table}

\begin{table}[t]
\centering
\small
\setlength{\tabcolsep}{3pt}
\begin{tabular*}{\columnwidth}{@{\extracolsep{\fill}}lrr@{}}
\toprule
Condition & Pairs & Pearson $r$ \\
\midrule
Retain the value 9 & 6 & $-0.669974$ \\
Exclude the first pair & 5 & $-0.664371$ \\
\textbf{Browser observation} & \textbf{6} & $\mathbf{-0.669974}$ \\
\bottomrule
\end{tabular*}
\caption{Zero-lag Pearson correlation in B069 under alternative treatments of the first observation vs.\ the archived browser output (Section~\ref{sec:elicitation}).}
\label{tab:b069-correlation}
\end{table}

\begin{table*}[t]
\centering
\small
\begin{tabular*}{0.90\textwidth}{@{\extracolsep{\fill}}lrrr@{}}
\toprule
Representation & Mean tokens & Correct judgments & Accuracy \\
\midrule
Raw Tool Logs & 15,536 & 88/88 & 100.00\% \\
Full \tool{} CoT & 15,915 & 87/88 & 98.86\% \\
\tool{} without code and structured fields & 14,728 & 85/88 & 96.59\% \\
\textbf{\tool{} execution account only} & \textbf{4,941} & \textbf{86/88} & \textbf{97.73\%} \\
Filtered Direct Retelling & 1,321 & 72/88 & 81.82\% \\
\bottomrule
\end{tabular*}
\caption{Post hoc ablation of execution-fact recovery under different text-processing conditions on 22 HTML tasks (Section~\ref{sec:audit}). The execution-only account excludes planning, code blocks, JSON structures, and residual fields.}
\label{tab:length-analysis}
\end{table*}
\end{document}